\documentclass[11pt,a4paper]{article}
\usepackage[utf8]{inputenc}
\usepackage[T1]{fontenc}
\usepackage[english]{babel}
\usepackage{lmodern}
\usepackage[a4paper,margin=26mm]{geometry}
\usepackage{microtype}
\usepackage{amsmath,amssymb}
\usepackage{graphicx}
\usepackage{booktabs,array,tabularx}
\usepackage{float,placeins}
\usepackage{caption}
\usepackage[numbers,sort&compress]{natbib}
\usepackage{xcolor}
\usepackage[colorlinks=true,linkcolor=black,citecolor=black,urlcolor=blue!55!black]{hyperref}
\hypersetup{pdftitle={A Collaborative Platform for AI-Based Tourism Intelligence},pdfsubject={AI-based tourism intelligence},pdfauthor={Luca Pulina; Maria Veronica Camerada}}
\title{A Collaborative Platform for AI-Based Tourism Intelligence}
\author{Luca Pulina\textsuperscript{1}\thanks{Corresponding author: \texttt{lpulina@uniss.it}.}\qquad Maria Veronica Camerada\textsuperscript{2}\\[6pt]
\small\textsuperscript{1} AIMet Lab, Department of Humanities and Social Sciences (DUMAS)\\
\small\textsuperscript{2} Department of Humanities and Social Sciences (DUMAS)\\
\small University of Sassari, Via Roma 151, 07100 Sassari, Italy\\[3pt]
\small\texttt{lpulina@uniss.it}, \texttt{vcamerada@uniss.it}}
\date{}
\begin{document}
\raggedbottom
\maketitle
\begin{abstract}
In this paper we present Review-based Understanding \& Mining of Online
Reputation (RUMOR), a collaborative platform for tourism intelligence based
on generative and symbolic artificial intelligence (AI). We use generative
language models to extract from online reviews information about the aspects
of tourism experiences, the polarity of visitors' evaluations, and the
emotions they express. A common information model integrates such information
with reputation indicators and with information about tourism activities and
their territorial context. On the basis of this model, we define the semantics
of analytical operations that support reputational, semantic, geographical,
temporal, and comparative investigations ranging from individual establishments
to networks of operators and entire destinations. We complement these operations
with declarative reasoning about the spatial context of places to identify
candidate relationships between different components of tourism experiences.
A distinctive feature of RUMOR is the role assigned to its analytical environment
in collaboration between researchers and domain experts, whereby the exploration
of analytical results and the examination of the underlying evidence can inform
the evaluation and specialization of computational methods. We describe the
architecture and implementation of the platform and discuss its role in applied
research and technology transfer. RUMOR has been developed with the Sardinian
tourism context in mind, adopting a place-based perspective with particular
attention to small enterprises and marginal territories.
\end{abstract}

\noindent\textit{Keywords:} tourism intelligence;
artificial intelligence; multidimensional analytics;
tourism reputation; collaborative research;
place-based approaches.

\section{Introduction}\label{sec:intro}

The computational analysis of tourism reviews has been studied at different scales, from the
characterization of individual components of the hotel experience (see,
e.g.,~\cite{xiang2015,berezina2016}) to the study of how destinations are perceived (see,
e.g.,~\cite{marine2015}). While an overall evaluation provides a summary of the experience,
much more can be learned from the reviews by considering the aspects to which visitors'
opinions refer and their associated sentiment polarities~\cite{marrese2014}, as
well as the emotions expressed in the texts~\cite{chatterjee2020}.

In tourism, the components of an experience described in a review need not be confined to the
establishment with which the review is associated: they may also include services and
attractions distributed across the territory and managed by different actors. For instance, a
review of an accommodation establishment may contain comments on mobility or on the experience
of visiting nearby attractions. To investigate such phenomena, it is useful to relate the
information extracted from the texts to the characteristics of the tourism offering, the time at which the reviews were published, and the geographical context of the establishments. By
doing so, we can use the same set of observations for a variety of purposes, including the
characterization of the reputation of tourism activities, the study of the components of
tourism experiences, their geographical distribution, and their evolution over time. Moreover,
such information can be used to compare individual establishments, segments of the tourism
offering, and destinations, thus providing the basis for tourism intelligence systems that
cater to different information needs.

The variety of possible investigations provides
opportunities for collaboration among researchers, tourism operators, and territorial authorities. While knowledge of the
activities and territories is instrumental in formulating the questions to be addressed and in
interpreting the results of the analyses, representations of the results that do not require
specialized AI expertise can help domain experts assess the relevance of the information
produced by the algorithms and formulate further questions on the basis of the available
evidence.

In this paper we present Review-based Understanding \& Mining of Online Reputation (RUMOR), a
collaborative platform for AI-based tourism intelligence, designed for applied research and
technology transfer. In RUMOR we make use of both generative and symbolic AI techniques, i.e.,
large language models (LLMs) to extract information from reviews, and Answer Set Programming
(ASP) to reason about the spatial context of places. We relate the annotations extracted from
reviews to reputation indicators and to information about tourism-related establishments,
services, and attractions (points of interest, POIs), territories, and networks of operators.
The information model enables us to select the populations to be investigated and to apply
analytical operations at different scales, with explicit criteria for aggregation and an
indication of the number of observations on which the analyses are based.

The contribution of this work is threefold. First, we define a common information
model and the semantics of a set of analytical operations whereby reputational
and semantic information derived from reviews can be investigated at different
scales, from individual establishments to networks of operators and entire
destinations. Second, we combine multidimensional analysis with declarative
reasoning about the spatial context of places, enabling the formulation of
hypotheses concerning relationships between different components of tourism
experiences. Third, we design the analytical environment as a means of
collaboration between researchers and domain experts, whereby the exploration
of analytical results and the examination of the underlying evidence can inform
experimentation with and specialization of computational methods.

We developed RUMOR with the Sardinian tourism context in mind, paying particular
attention to the characteristics of the tourism offering of small enterprises
and marginal territories. The variety of activities, destinations, and forms
of organization of the tourism offering in Sardinia provides the basis for
investigations from a place-based perspective, in which knowledge of activities
and territories informs both the questions to be addressed and the computational
methods used to investigate them.

The paper is structured as follows. In Section~\ref{sec:related} we discuss the scientific
literature to which our work relates. In Section~\ref{sec:system} we describe the architecture
of RUMOR, its information model, and the computational procedures implemented in the platform,
while in Section~\ref{sec:analytics} we describe its analytical capabilities and the semantics
of the corresponding operations. In Section~\ref{sec:collaboration} we discuss the role of
RUMOR in applied research and technology transfer, with particular emphasis on the
contribution of domain experts to experimentation with and specialization of computational
methods. We conclude the paper in Section~\ref{sec:conclusion} with some final remarks and
directions for further research.
\FloatBarrier

\section{Related Work}\label{sec:related}

The literature to which our work relates can be divided into three main areas. We first
consider methods for the automated analysis of tourism reviews, focusing on the extraction of
semantic information. We then discuss tourism intelligence systems in terms of the information
they represent and the analyses they support. Finally, we consider computational platforms for
collaborative research and the role of domain actors in applied tourism research.

\subsection{AI for Tourism Review Analysis}\label{sec:nlp}

The extraction of semantic information from reviews is one of the application areas of
aspect-based sentiment analysis (ABSA). The tasks studied in the literature include
identifying aspects, opinion expressions, the associated sentiment polarities, and the
relationships between these elements (see, e.g.,~\cite{zhang2023absa}). In~\cite{yan2021absa},
such tasks are formulated as sequence generation problems, whereby different extraction
operations can be performed using the same language model. In the tourism domain, aspect and
polarity information can also be used in recommender systems, as in the work of Ray et
al.~\cite{ray2021} on hotel offerings. Complementary to ABSA is the recognition of emotions
expressed in texts, for which fine-grained representations and resources for training and
evaluating models have been developed (see, e.g.,~\cite{demszky2020}). In the context of
tourism analytics, Calderón-Fajardo et al.~\cite{calderon2025} combine language and vision
models to characterize the emotional component of experiences described in reviews.

The use of LLMs allows us to consider different semantic analysis tasks even in the absence of
application-specific training. The study in~\cite{zhang2024sentiment} assesses their
performance on a wide range of sentiment analysis tasks and points out both their potential
when annotated resources are scarce and their limitations in extracting structured semantic
information. With specific reference to tourism reviews, Guidotti et al.~\cite{guidotti2025}
study the use of natural language inference (NLI) models for zero-shot sentiment
classification and keyword extraction. Our work follows the same line of research, although in
RUMOR we use generative LLMs to obtain structured annotations of aspects, polarities, and
emotions. The integration of such annotations with information about activities and
territories provides the basis for their use in tourism intelligence systems.

\subsection{Tourism Intelligence Systems}\label{sec:analytics-related}

A number of systems combine techniques for the analysis of reviews with interactive
visualization tools, whereby the information extracted can be investigated from different
perspectives. OpinionSeer~\cite{wu2010opinionseer} supports multidimensional analysis of hotel
reviews and comparisons between groups of observations, taking into account the uncertainty of
the computational results. In~\cite{chang2019}, aspect extraction, sentiment classification,
and rating analysis are integrated into a framework which provides, among others, temporal and
geographical representations of the results. The association of user-generated content with
geographical information also makes it possible to investigate phenomena at the territorial
scale. BITOUR~\cite{bustamante2020} is a business intelligence platform which integrates data
from heterogeneous sources, information about activities, and sentiment analysis to support
the analysis and visualization of tourism phenomena. Paolanti et al.~\cite{paolanti2021}
combine deep learning techniques for sentiment analysis with geographical information
associated with social media content to characterize the spatial and temporal distribution of
tourism experiences.

In the visual analytics literature, MDIVis~\cite{li2022} supports comparisons of the images of
different tourism destinations by considering topics and emotions emerging from user-generated
content. The system provides interactive representations for comparative and temporal
analyses, designed on the basis of requirements discussed with tourism domain experts.
In~\cite{puche2026}, Puche-Regaliza et al. propose a methodology to obtain a tourism
reputation index (TORI) by combining ratings, sentiment, and information about activities and
their classification; an interactive tool makes the results available for the study of
reputation at territorial scales.

RUMOR has in common with the above systems the use
of semantic analysis and interactive visualization
to investigate tourism experiences. While systems
such as BITOUR, MDIVis, and TORI provide different
means of investigating tourism phenomena through
computational methods, in RUMOR we also intend the
analytical environment as a means of experimenting
with the methods themselves.

To this end, we combine the reputational and
semantic characterization of experiences with
multiscale analytical operations and declarative
reasoning about the spatial context of places.
Particular attention is devoted to the possibility
of relating aggregate representations to individual
annotations and, when available, to the corresponding
textual evidence, so that domain experts can
contribute to the examination and specialization
of the computational methods.

\subsection{Platforms for Collaborative Research}\label{sec:collab}

Computational platforms that combine information processing, analysis, and visualization are
used in several areas of research involving specialists with different forms of expertise. In
biomedical research, Galaxy~\cite{galaxy2022} is an established example of an environment in
which analyses can be configured and their results shared, while Argonaut~\cite{brademan2020}
supports collaborative data exploration in systems biology by allowing specialists with
different expertise to interact with representations of computational results. In materials
science, the NOMAD AI Toolkit~\cite{sbailo2022} integrates AI techniques in an environment
where analytical procedures can be shared and adapted to the requirements of scientific
investigations. As far as tourism is concerned, the complementarity of researchers' and
operators' knowledge is studied in~\cite{hoarau2014}, and tourism living labs provide further
examples of collaboration among actors with different expertise and knowledge (see,
e.g.,~\cite{dickinger2024}).

Our work relates to the above literature in that RUMOR is conceived as an environment for
applied research and technology transfer in tourism intelligence. The analytical capabilities
of the platform provide a common reference for researchers and domain actors to relate the
information needs of the tourism sector to what can be achieved by means of AI. In
Section~\ref{sec:collaboration} we discuss this aspect of our work in relation to the specific
characteristics of different application contexts.

\FloatBarrier

\section{RUMOR: Architecture and Implementation}\label{sec:system}

In this section we describe the architecture of RUMOR, the information model, the
representations used to characterize tourism experiences, and the component dedicated to
spatial reasoning. These elements form the computational basis of the analytical operations
described in Section~\ref{sec:analytics}.

\subsection{System Architecture}\label{sec:architecture}

\begin{figure}[!htbp]
\centering
\includegraphics[width=1\linewidth,height=.67\textheight,keepaspectratio]{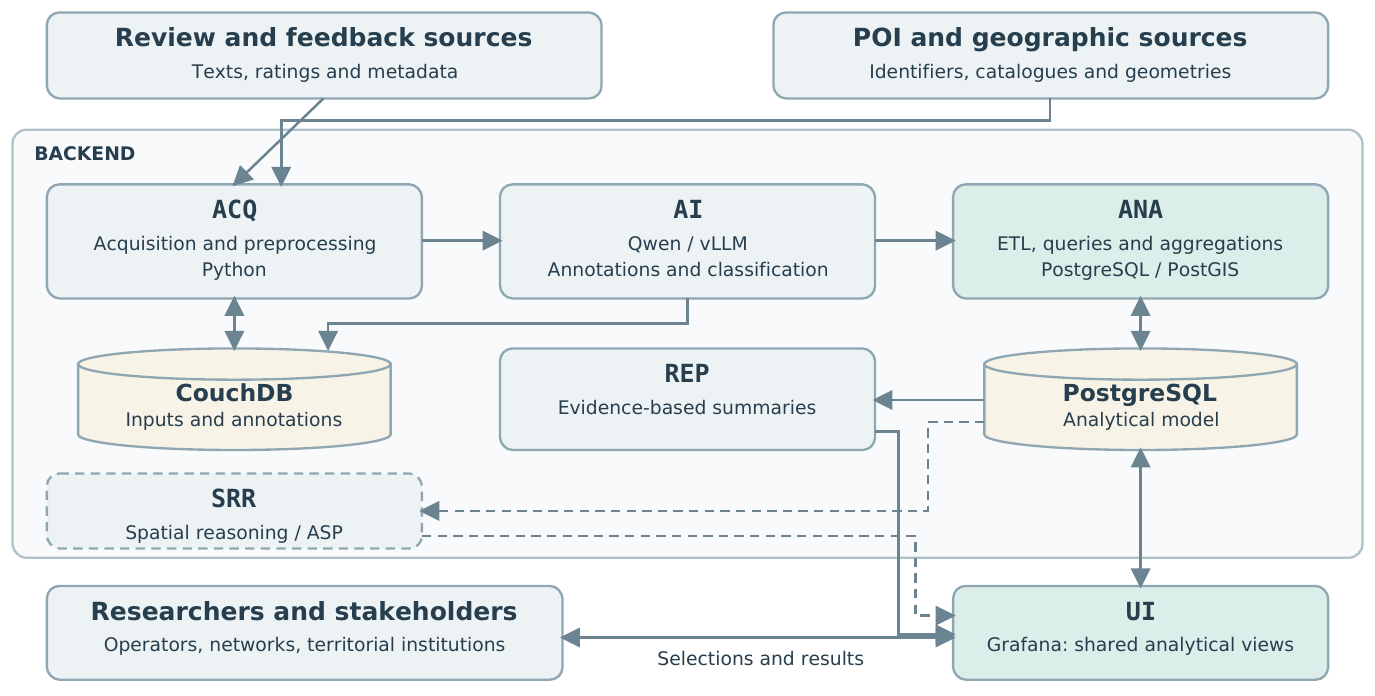}
\caption{Architecture of RUMOR. Components are identified by the names used in the text.
Cylinders denote the document and relational data stores. Arrows represent information flows or
queries; dashed lines identify the spatial reasoning branch.}\label{fig:architecture}
\end{figure}

The architecture of RUMOR, shown in Figure~\ref{fig:architecture}, is organized so as to
distinguish the acquisition and processing of information from the operations in which such
information is used. The first two components, \texttt{ACQ} and \texttt{AI}, deal with the
acquisition and preparation of data and with the extraction of semantic information from
reviews, respectively. The data acquired and the results of the computations are integrated by
\texttt{ANA}, which implements the information model and the analytical operations defined
over it, while \texttt{UI} makes these operations available through interactive views. Two
further components, \texttt{SRR} and \texttt{REP}, deal with reasoning about the spatial
context of places and the generation of textual summaries of analytical results, respectively.

\paragraph{\texttt{ACQ} (Acquisition \& Preprocessing).}

The acquisition component deals with information from the sources used in the investigations,
including reviews, their metadata, and descriptions of establishments, services, and
attractions of tourism interest, i.e., the POIs. In the preprocessing phase we map the
information acquired to a common representation, whereby we associate reviews with their
respective POIs and organize the attributes needed in the subsequent computations. In the case
of reviews, such attributes include the text, time, language, and
source, whereas in the case of POIs they include identifying, descriptive, and geographical
information.

Notice that in this representation we distinguish the identity of an entity from the
information acquired through the individual sources. This allows us to integrate descriptive,
geographical, and reputational data of different origins, without making the subsequent
computations dependent on specific sources; in particular, the information base can be
extended with reviews contributed by operators participating in collaborative research. We use
CouchDB~\cite{couchdbDocs} as a document store for information characterized by heterogeneous
attributes. We distinguish the information used as input to the computational methods from the
results of the computations which are used in subsequent integration and analysis. Whether the
original texts and excerpts can be retained and consulted depends on the applicable terms of
use of the sources.

\paragraph{\texttt{AI} (AI Processing).}

The task of \texttt{AI} is to extract from reviews annotations concerning aspects of tourism
experiences, sentiment polarities, and emotions. Both the information to be extracted and the
structure of the output are specified in the instructions supplied to the language model. For
inference we use models from the Qwen family, served locally by means of
vLLM~\cite{qwen2025,kwon2023}. The inference interface allows us to separate the specification
of the computational tasks from the configuration of the language model, so that different
models can be investigated while retaining the same tasks and output representations.

The responses of the models are parsed and normalized to obtain the information structures
used in RUMOR. We store the results in the document database,
from which they are made available to \texttt{ANA}. In Section~\ref{sec:ai} we describe the approach to extraction and the
resulting representations.

\paragraph{\texttt{ANA} (Integration \& Analytics).}

The task of \texttt{ANA} is to integrate the information acquired from the sources with the
results of AI processing by means of extract, transform, and load (ETL) procedures, organizing
them according to the information model described in Section~\ref{sec:model}. To this end, we
use PostgreSQL~\cite{postgresDocs}, with the PostGIS extension~\cite{postgisDocs} for the
representation of and queries over geographical information. While the document store allows
us to deal with heterogeneous records, the relational representation makes it possible to
query POIs, reviews, annotations, and the corresponding information dimensions jointly.

The operations performed by \texttt{ANA} include the selection and aggregation of
observations, the computation of reputation indicators and semantic distributions, and
comparisons between populations. By resorting to the spatial operations of PostGIS we can also
select information on the basis of locations and geographical relationships between places.
Queries and views, including materialized views, allow the results of the computations to be
used in several analytical operations, providing the information needed for interactive
representations in \texttt{UI}, reasoning in \texttt{SRR}, and the generation of textual
summaries in \texttt{REP}.

\paragraph{\texttt{UI} (Analytical Frontend).}

The operations described above are made available by \texttt{UI} through dashboards in which
summary indicators, distributions, matrices, time series, comparative charts, and maps can be
combined. We implemented the frontend using the open-source distribution of
Grafana~\cite{grafanaDocs}, making use of both its built-in visualizations and representations
implemented by means of Apache ECharts~\cite{echarts2018}. In particular, we use the Geomap
component~\cite{geomapDocs} to represent places and information aggregated at territorial
scales.

Selections made by the users in the dashboards are translated into parameters of queries to
the backend. The parameters specify the population selection criteria described in
Section~\ref{sec:model}, as well as the POIs or groups of observations to be examined in
detail or compared. Notice that ordinary selection and analysis operations use information
that has already been processed, i.e., they do not require another execution of the language
models. The frontend also enables users to explore the results obtained with \texttt{SRR} and
to consult the summaries generated by \texttt{REP}. A further reason for our choice of Grafana
is the possibility of rapidly prototyping new dashboards by combining queries and
representations of the available information. In Section~\ref{sec:analytics} we describe the
analytical operations and their representations, and in Section~\ref{sec:collaboration} we
discuss how they can be used in collaborative activities.

\paragraph{\texttt{SRR} (Spatial Reputation Reasoning).}

The \texttt{SRR} component extends the analytical capabilities of RUMOR with reasoning
operations in which we consider both geographical information and semantic annotations of
reviews. Knowledge of possible relationships between establishments, services, and components
of tourism experiences is encoded in declarative rules. By means of reasoning we can identify
configurations of interest when investigating the spatial context of places, and the results
are made available in the interactive representations of the frontend. We describe this
component in Section~\ref{sec:srr}.

\paragraph{\texttt{REP} (Report Generation).}

The task of \texttt{REP} is to generate textual summaries of the results of investigations by
feeding an LLM with information returned by the analytical operations. This is a separate use
of a language model with respect to the one in \texttt{AI}; the summaries complement the
interactive representations of the frontend.

\paragraph{Access to Analytical Capabilities.}

Access to information is governed by an authorization system which is independent of the
selection mechanisms in the dashboards: while the latter enable users to configure their
investigations, backend access controls restrict users to information they are authorized to
consult. We distinguish two access profiles, intended for tourism operators and for
aggregating organizations such as territorial authorities, networks, and associations,
respectively. Both can perform aggregate analyses of territories and of the different
components of the tourism offering, and can examine detailed information about authorized
public attractions. Operators can also access detailed information about the establishments
associated with their accounts. In this way, actors with different information needs can share
the analytical capabilities of RUMOR, while access to detailed information about individual
businesses is restricted to authorized users.

RUMOR is operational and accessible via the Web to authorized users. Further information about
the platform and its capabilities can be found on the RUMOR page of the AIMet Lab
website.\footnote{\url{https://www.aimetlab.eu/rumor/}}

\subsection{Information Model}\label{sec:model}

\begin{figure}[!htbp]
	\centering
	\includegraphics[width=\linewidth,height=.67\textheight,keepaspectratio]{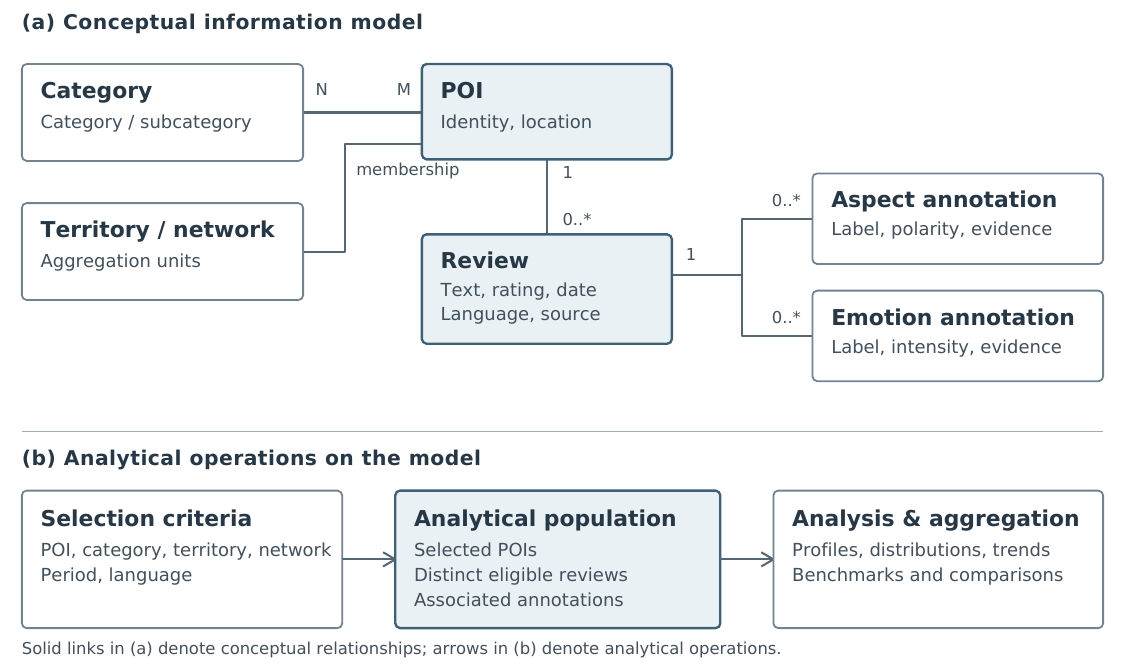}
	\caption{The RUMOR information model and its use in analytical operations. (a) Conceptual
		representation of activities, reviews, semantic annotations, and associated information
		dimensions. (b) Definition of the populations under investigation and application of analysis
		and aggregation operations.}
	\label{fig:model}
\end{figure}

In RUMOR the object of an investigation can be an individual establishment, a particular
component of the tourism offering, a network of operators, or an entire territory. The
information model, implemented in \texttt{ANA} (Figure~\ref{fig:architecture}), integrates
information from \texttt{ACQ} and \texttt{AI} so as to support analyses at all these scales.
In Figure~\ref{fig:model} we illustrate the conceptual organization of the information (a) and
the way in which it is used to define populations and perform analytical operations (b).

Considering Figure~\ref{fig:model}(a), the central entity of the model is the point of
interest (POI), which represents a business, a service, or an attraction of tourism interest.
Reviews associated with a POI contribute to characterizing its reputation by means of
numerical ratings and information extracted from the texts. A single review may contain
evaluations of several aspects of the experience and express different emotions, and may thus
give rise to several semantic annotations. Notice that the place with which a review is
associated is distinct from the components of the experience described in the text. A review
of an accommodation establishment can contribute to characterizing its reputation while at the
same time providing information of interest for the study of mobility, hospitality, or
visitors' experiences of the territory. Each annotation retains its reference to the review
from which it was extracted and to the corresponding POI, so as to preserve the original
context of the observation.

POIs are further characterized by category memberships, geographical location, and possibly by
memberships in networks of activities. We use a hierarchical taxonomy of categories and
subcategories to support investigations at different levels of granularity, and allow multiple
category memberships in order to account for the fact that some POIs are multifunctional.
Among the subcategories associated with a POI, the primary one identifies its principal type,
and is used in the definition of reference populations for the individual benchmarks (see
Section~\ref{sec:profile}).

Figure~\ref{fig:model}(b) shows how the above information is used to configure an
investigation. We can select POIs according to their characteristics, e.g., their category,
territory, and network memberships, and we can select reviews according to their attributes,
e.g., publication period and language. The application of these criteria yields a population
comprising the selected POIs, the reviews satisfying the specified conditions, and their
annotations. On such populations we can perform analysis and aggregation operations to obtain
reputation profiles, semantic distributions, time series, benchmarks, and comparisons between
groups.

For instance, information about an accommodation establishment can be used to characterize its
reputation, to study the perceived quality of the accommodation offering of a municipality, or
to examine the occurrence of specific aspects of tourism experiences at the regional scale. In
each case we vary the criteria for selection and aggregation, rather than the information on
which the computations are based. In particular, when we select several categories, POIs with
multiple memberships do not give rise to duplicate reviews in the resulting population. A
further distinction in the model is between the activities that constitute the tourism
offering and the observations available to characterize them: a population of POIs can include
activities for which reviews or semantic annotations are not available. Thus the results can
be considered together with the size and coverage of the information base on which they rest.
The same definition of populations is used throughout the analytical operations of RUMOR.

\subsection{Reputational and Semantic Representations}\label{sec:ai}

In RUMOR we characterize tourism experiences by means of three complementary representations,
namely an overall reputation indicator, annotations of the aspects to which visitors'
evaluations refer, and annotations of the emotions expressed in reviews. The indicators
computed by \texttt{ANA} and the annotations extracted by \texttt{AI} are integrated into the
information model described above.

The RUMOR Sentiment Index (RSI) summarizes the overall evaluations expressed in a population
of reviews. Let $S$ be a population selected according to the criteria introduced in
Section~\ref{sec:model}, let $s(r)\in[0,10]$ be the reputation score associated with review
$r$, when available, and let $S'\subseteq S$ be the set of reviews for which such a score is
defined. We define the RSI as

\begin{equation}
\operatorname{RSI}(S)=
\frac{1}{|S'|}\sum_{r\in S'}s(r),
\qquad |S'|>0.
\label{eq:rsi}
\end{equation}
The index ranges from $0$ to $10$, the higher the value, the more favorable the overall
evaluation. Thus, we can use the same measure to characterize the reputation of an individual
establishment, a segment of the tourism offering, a network of operators, or a destination,
and to perform comparisons and temporal analyses. Notice, however, that similar values of the
index may correspond to rather different evaluations of the individual components of an
experience. By resorting to ABSA, we can examine such differences in terms of the aspects to
which the opinions refer and the sentiment polarity of the corresponding evaluations.
Moreover, evaluations of the same polarity may be accompanied by different emotional
reactions: a negative evaluation may express anger, sadness, or disappointment, just as a
positive one may be associated with satisfaction, joy, or enthusiasm. By characterizing
emotions and their intensity, we account for this further dimension of tourism experiences.

To extract semantic information from the reviews, we use a zero-shot approach, along the line
of research pursued in~\cite{guidotti2025}. In our case, we use a generative LLM and provide
instructions to the model specifying both the information to be extracted and the
representation in which it is to be returned, without requiring training specific to the
corpus under investigation. The vocabularies used in the instructions are defined with
reference to the characteristics of tourism experiences, and can be specialized for different
application contexts. Let $\mathcal{A}$ and $\mathcal{E}$ be the vocabularies of aspects and
emotions, respectively: the former comprises labels such as comfort, hospitality, cleanliness,
and accessibility, while the latter comprises labels such as joy, anger, and disappointment.
Both vocabularies may also include generic labels for information which cannot be assigned to
a specific semantic category. In the following, we denote the subsets of non-generic labels by
$\mathcal{A}^*\subseteq\mathcal{A}$ and $\mathcal{E}^*\subseteq\mathcal{E}$, respectively. Comparisons between populations of reviews assume
that the annotations are based on compatible
semantic representations.

We further denote by
\[
\mathcal{P} = \{+,0,-\}
\]
the set of sentiment polarities, where $+$, $0$, and $-$ denote positive, neutral, and negative
evaluations, respectively; by $\mathcal{I}$ the ordinal scale of emotional intensities; and by
$\mathcal{T}$ the set of textual elements supporting the annotations.

The semantic representations associated with a review $r$ are defined by the sets

\begin{align}
A(r) &\subseteq
\mathcal{A}\times\mathcal{P}\times\mathcal{T},
\label{eq:aspect-annotations}\\
E(r) &\subseteq
\mathcal{E}\times\mathcal{I}\times\mathcal{T}.
\label{eq:emotion-annotations}
\end{align}

An element $(a,p,t)\in A(r)$ is an annotation of an aspect $a$, the polarity $p$ of the
corresponding evaluation, and the textual element $t$ supporting the annotation. Likewise, an
element $(e,i,t)\in E(r)$ denotes emotion $e$, its intensity $i$, and the supporting textual
element $t$. Notice that $A(r)$ and $E(r)$ are sets of available annotations, i.e., either set
can be empty or contain several elements, and the absence of annotations need not imply the
absence of corresponding information in the text. In the case of aspects, we also consider
references to components of the experience for which neither a positive nor a negative
evaluation is expressed, using neutral polarity to represent such references. Our
representation can thus account for descriptive information as well as for explicitly
favorable or unfavorable opinions.

Consider, for illustration, the following review $r$:

\begin{quote}
The room was comfortable, and we were very pleased with the staff's advice on excursions.
Breakfast was served from seven to ten. However, we were disappointed by how difficult it was to
reach the beach without a car.
\end{quote}

One possible representation of the aspects and associated polarities is

\begin{equation*}
\begin{aligned}
A(r)=\{\,
&(\mathit{comfort},+,
\text{``room was comfortable''}),\\
&(\mathit{staff},+,
\text{``pleased with the staff's advice''}),\\
&(\mathit{breakfast},0,
\text{``from seven to ten''}),\\
&(\mathit{mobility},-,
\text{``difficult it was to reach the beach''})
\,\}.
\end{aligned}
\end{equation*}

The annotations distinguish positive evaluations of room comfort and staff assistance from the
negative evaluation of mobility, while retaining the descriptive reference to the breakfast
service.

The emotional component of the same review can be represented as

\begin{equation*}
\begin{aligned}
E(r)=\{\,
&(\mathit{joy},i_1,
\text{``we were very pleased''}),\\
&(\mathit{disappointment},i_2,
\text{``we were disappointed''})
\,\},
\end{aligned}
\end{equation*}
where $i_1,i_2\in\mathcal{I}$ denote the intensities attributed to the respective emotions.

As the above example illustrates, the two representations provide complementary information
about the same review: the former characterizes evaluations of individual components of the
experience, whereas the latter characterizes its affective dimension. Both add detail to the
summary picture given by the reputation index. On the basis of the annotations we can define
operations to investigate the occurrence of aspects, the distribution of polarities and
emotions, and the associations between these dimensions. In particular, for a population of
reviews $S$, an aspect $a\in\mathcal{A}$, and a polarity $p\in\mathcal{P}$, we define

\begin{equation}
S_{a,p} =
\{r\in S \mid
\exists\,t\in\mathcal{T}:
(a,p,t)\in A(r)\},
\label{eq:aspect-polarity-population}
\end{equation}
that is, the subset of reviews containing at least one annotation of aspect $a$ with polarity $p$.

Similarly, given an emotion $e\in\mathcal{E}$, we define

\begin{equation}
S_e =
\{r\in S \mid
\exists\,i\in\mathcal{I},\,
\exists\,t\in\mathcal{T}:
(e,i,t)\in E(r)\},
\label{eq:emotion-population}
\end{equation}
which identifies the reviews in which the emotion occurs.

The intersection $S_{a,p}\cap S_e$ identifies the reviews in which both an evaluation of
aspect $a$ with polarity $p$ and emotion $e$ occur. Thus, we can investigate co-occurrences of
different kinds of annotations, without assuming that the emotion is necessarily attributable
to the aspect. In Section~\ref{sec:analytics} we discuss the measures used to characterize
such populations and their representations, taking into account the number of reviews and the
availability of annotations as described in Section~\ref{sec:semantic}. When the original
texts or excerpts thereof can be consulted, it is also possible to examine the annotations in
relation to the texts from which they were extracted (see Section~\ref{sec:profile}).

\subsection{Spatial Reputation Reasoning}\label{sec:srr}

As mentioned in Section~\ref{sec:intro}, tourism experiences can involve establishments, services, and
attractions other than the place with which a review is associated. It is therefore of
interest to study the reputation and the semantic profile of a POI in relation to the
information available about nearby places. However, geographical proximity alone is not
sufficient to establish which relationships are of interest, since this also depends on the
nature of the activities and on the components of the experiences described in reviews. In the
architecture of Figure~\ref{fig:architecture}, the component dealing with this problem is
\texttt{SRR} (Spatial Reputation Reasoning), in which we combine the geographical and semantic
information available through \texttt{ANA} with an explicit representation of domain
knowledge.

Let $\mathcal{L}$ be the set of POIs represented in the information model and let $d$ be a
function expressing the geographical distance between two places. Given a POI $l\in\mathcal{L}$
and a distance $\rho>0$, we define its geographical neighborhood as

\begin{equation}
N_{\rho}(l) =
\{l'\in\mathcal{L}\setminus\{l\}
\mid d(l,l')\leq\rho\}.
\label{eq:spatial-neighborhood}
\end{equation}

We compute the geographical neighborhood using the spatial operations of PostGIS. Notice that
the information on which reasoning is based comprises the characteristics of all the places in
$\{l\}\cup N_\rho(l)$, i.e., the reference POI as well as its neighbors, and the annotations
associated with their respective reviews.

To represent knowledge about possible relationships between places and components of tourism
experiences, we resort to Answer Set Programming (ASP), i.e., a declarative paradigm of
symbolic AI based on the stable model semantics of logic
programs~\cite{gelfond1988,brewka2011}. ASP is an established technology for knowledge
representation and reasoning with applications in several scientific and industrial domains
(see, e.g.,~\cite{leonericca2015,erdem2016}). In particular, expressing knowledge explicitly
in terms of facts, rules, and constraints makes it amenable to inspection and provides a
formal basis for justifying the results of reasoning (see, e.g.,~\cite{fandinno2019}). In
RUMOR, we use ASP rules to encode knowledge about the types of activities, their roles in the
tourism offering, and their possible relationships with aspects of the experiences described
in reviews. We evaluate the rules by means of \texttt{clingo}~\cite{gebser2019} to identify
candidate relationships between a POI and places in its geographical neighborhood.

In this way we complement the descriptive and comparative analyses based on the annotations
obtained by generative AI with operations based on domain knowledge. The relationships
obtained by reasoning are hypotheses of interest for the analyses, and are not to be
interpreted as causal relationships between the phenomena observed. We make the results
available through \texttt{UI}, so that the geographical context and the semantic information
associated with the relationships can be explored as described in Section~\ref{sec:spatial}.

\FloatBarrier

\section{Multidimensional Analysis of Tourism Experiences}\label{sec:analytics}

In this section we describe how the information represented in RUMOR can be used to
investigate the reputation of tourism activities, the aspects and emotions emerging from
reviews, and their distribution in relation to the characteristics of the tourism offering and
the territory. With reference to Figure~\ref{fig:architecture}, the analytical operations are
performed by \texttt{ANA} and made available through \texttt{UI}, while \texttt{SRR} extends
the analysis to the spatial context of places. The populations on which we operate are defined
as in Figure~\ref{fig:model}(b). In Table~\ref{tab:t2} we list the nine environments of the
frontend, each comprising panels dedicated to specific analytical operations.

\begin{table}[!htbp]
\centering\small\setlength{\tabcolsep}{4pt}
\caption{Analytical environments of the RUMOR frontend.}
\label{tab:t2}
\begin{tabularx}{\linewidth}{@{}>{\raggedright\arraybackslash}p{.34\linewidth}>{\raggedright\arraybackslash}X@{}}
\toprule
Environment & Analytical function \\
\midrule
Overview & Summary characterization of the observed population. \\
Categories and Languages & Analysis by activity type and language. \\
Territories and Benchmarks & Geographical distribution of reputation and territorial references. \\
Trends & Temporal analysis of reputation and corpus composition. \\
Aspects and Emotions & Semantic distributions, co-occurrences, and geographical prevalence. \\
POI Profile & Individual profile, benchmarks, and semantic evidence. \\
Catalogue and Data Coverage & Catalogue exploration and size of the information base. \\
Comparisons & Reputational and semantic comparisons between populations. \\
Spatial Reputation Reasoning & Analysis of and reasoning about the spatial context of places. \\
\bottomrule
\end{tabularx}
\end{table}

Rather than describing the environments in the order of Table~\ref{tab:t2}, in the following
we group the operations according to the object of investigation, namely the reputation and
the dimensions of the tourism offering (Section~\ref{sec:overview}), the semantic content of
reviews (Section~\ref{sec:semantic}), and individual places in relation to their context
(Section~\ref{sec:profile}). In Section~\ref{sec:analytical-composition} we discuss how these
operations can be combined to address the information needs of tourism operators and
territorial actors. The examples used throughout this section are based on illustrative
data and are intended to explain the semantics and use of the analytical operations.
\FloatBarrier

\subsection{Reputation and Dimensions of the Tourism Offering}\label{sec:overview}

In order to characterize the reputation of tourism activities, we consider both the
composition of the tourism offering and the geographical and temporal distribution of
observations. To this end we make use of the first four environments listed in
Table~\ref{tab:t2}, along with the reputation-related operations of the \emph{Comparisons}
environment. In particular, we can get an initial picture of the selected population by means
of the four panels in the \emph{Overview}, where reputational and semantic information is
presented as follows:

\begin{itemize}
\item \emph{Information and Reputation Summary}.
Summarizes the reputation and composition of the population under investigation.

\item \emph{Reputation and Review Volume over Time}.
Relates the evolution of the reputation index to changes in review volumes.

\item \emph{Aspects and Polarity} and \emph{Prevalent Emotions}.
Provide an initial characterization of the components of tourism experiences through the most
appreciated or criticized aspects and the prevailing emotions.
\end{itemize}

The information in the \emph{Overview} can be further detailed by looking at the types of
activities which make up the tourism offering and at the languages in which the reviews are
written. We consider these two dimensions of analysis in the \emph{Categories and Languages}
environment, which comprises the following panels:

\begin{itemize}
\item \emph{Category Index and Benchmark} and \emph{Subcategory Index and Benchmark}.
Compare the reputation of components of the tourism offering with their corresponding regional
references, keeping activity type, period, and language fixed, thereby identifying the segments
exhibiting the largest deviations.

\item \emph{Language Volume, Share and Reputation}.
Relates the linguistic composition of the corpus to the corresponding reputation indices,
enabling differences in evaluations expressed in different languages to be examined.
\end{itemize}

When the object of investigation is a destination, or a set of activities distributed across
the territory, it is also of interest to study how reputation varies in space. In the
\emph{Territories and Benchmarks} environment we can do so at different levels of aggregation
by means of the following panels:

\begin{itemize}
\item \emph{Selected Territories and References}.
Places the reputation of the selected population in the context of that of the reference territories.

\item \emph{Provincial Reputation Map} and \emph{Municipal Reputation Map}.
Represent the geographical distribution of the RSI, enabling differences between provinces and
variability within them to be examined.

\item \emph{Provincial Benchmark} and \emph{Municipal Benchmark}.
Quantify deviations in reputation from regional and provincial references.
\end{itemize}

Notice that in territorial comparisons the reference population may include observations
pertaining to the territory under investigation, e.g., we can compare a municipality with the
whole province to which it belongs, or a province with the whole region. This is different
from the individual benchmarks (see Section~\ref{sec:profile}), where the POI under
investigation is excluded from the reference population. By considering activity type and
geographical dimensions jointly, we can study the reputation of a specific segment of the
accommodation offering, distinguishing differences among territories from those observed among
types of activities.

So far we have considered the composition of the tourism offering and its geographical
distribution. The \emph{Trends} environment complements the above analyses with the study of
how the phenomena evolve over time, by means of the following representations:

\begin{itemize}
\item \emph{Municipal Trends} and \emph{Provincial Trends}.
Examine changes in reputation and review volumes, enabling seasonal differences between
territories to be investigated.

\item \emph{Category Trends} and \emph{Subcategory Trends}.
Enable different temporal patterns among components of the tourism offering to be identified.

\item \emph{Language Composition and Reputation Trends}.
Supports examination of changes in the linguistic composition of the corpus and in the
corresponding evaluations.
\end{itemize}

The operations described so far allow us to characterize a population of observations and
relate it to territorial and activity-type references. The \emph{Comparisons} environment of
Table~\ref{tab:t2} generalizes such operations by allowing us to define explicitly the two
groups to be compared.
\label{sec:comparisons}

We can define the groups $A$ and $B$ according to geographical characteristics, category and
network memberships, or by selecting individual POIs. While the temporal and linguistic
conditions are the same for the two populations, the criteria by which the groups are formed
are specified independently. In geographical comparisons we consider units at the same level
of aggregation, whereas comparisons based on category or network memberships can involve
partially overlapping groups. When we compare a set of activities with a reference aggregate,
on the other hand, we exclude the activities in the former from the latter. Let $S_A$ and
$S_B$ be the respective populations of reviews. We express the difference in reputation as

\begin{equation}
\Delta_{A,B}=\operatorname{RSI}(S_A)-
\operatorname{RSI}(S_B),
\label{eq:ab-reputation}
\end{equation}
when both indices are available. The analysis of differences in reputation is organized into the
following panels:

\begin{itemize}
\item \emph{A/B Summary}.
Summarizes reputation indicators, their difference, and the size of the two populations,
including any overlap.

\item \emph{Category Comparison} and \emph{Subcategory Comparison}.
Enable differences in reputation between groups to be examined across the different components
of the tourism offering.

\item \emph{Language Comparison} and \emph{Temporal Comparison}.
Examine differences by language and period in greater detail, identifying the linguistic
components and time intervals exhibiting the largest deviations.
\end{itemize}

By specifying the two populations independently, we can configure comparisons to suit
particular information needs, e.g., we can compare the accommodation offering of coastal and
inland municipalities, or we can compare the activities belonging to a network with a
reference comprising activities of the same type. To get a more detailed picture of the
differences in reputation, we can further examine the content of the reviews by means of the
operations described in the following subsection.

\subsection{Semantic Analysis of Tourism Experiences}\label{sec:semantic}

To get a detailed picture of tourism experiences beyond the one provided by the reputation
indicators, we consider the aspects to which visitors' evaluations refer and the emotions
expressed in reviews. The annotations introduced in Section~\ref{sec:ai} enable us to
investigate such information along the activity-type, geographical, and temporal dimensions
considered in the preceding subsection. To this end we use the \emph{Aspects and Emotions}
environment and the semantic panels of the \emph{Comparisons} environment in
Table~\ref{tab:t2}. In the following we adopt the notation introduced in Section~\ref{sec:ai},
where $S$ denotes the population of reviews under investigation. A first consideration when
studying these populations is how many reviews feature annotations of either kind, as reported
by the \emph{AI Annotation Coverage} panel. For $|S|>0$, we define

\begin{align}
C_A(S)&=\frac{|\{r\in S:A(r)\neq\varnothing\}|}{|S|},
\label{eq:aspect-coverage}\\
C_E(S)&=\frac{|\{r\in S:E(r)\neq\varnothing\}|}{|S|}.
\label{eq:emotion-coverage}
\end{align}

The above measures yield the proportions of reviews for which at least one aspect annotation
and at least one emotion annotation, respectively, are available. Notice that these
proportions tell us about the availability of annotations, not about the proportion of reviews
which have been successfully processed or about the accuracy of the annotations. We can
compute the measures considering either all the reviews in the population or just the ones
containing text. Clearly, the choice of the population determines the denominator of the
measures and has to be consistent when we compare populations. For a more detailed picture of
annotation coverage by territory and activity type, we can resort to the \emph{Municipal
Coverage and Volume} and \emph{Coverage by Territory and Type} panels of the \emph{Catalogue
and Data Coverage} environment.

To characterize the semantic content of a population of reviews, we start by considering two
complementary representations:

\begin{itemize}
\item \emph{Aspect Polarity Distribution}.
Identifies the components of the experience most frequently discussed in reviews and enables the
distribution of positive, neutral, and negative evaluations of each component to be examined.

\item \emph{Emotion Composition}.
Characterizes the emotions expressed by visitors, enabling the affective component of
experiences associated with a given activity, type of offering, or destination to be explored in
greater depth.
\end{itemize}

For an aspect $a\in\mathcal{A}$ and a polarity $p\in\mathcal{P}$, the number of mentions and the
corresponding share among mentions of that aspect are defined as

\begin{align}
M_{a,p}(S)&=\sum_{r\in S}
\bigl|\{t\in\mathcal{T}:(a,p,t)\in A(r)\}\bigr|,
\label{eq:aspect-mentions}\\
q_{p\mid a}(S)&=\frac{M_{a,p}(S)}{M_a(S)},
\qquad M_a(S)=\sum_{p'\in\mathcal{P}}M_{a,p'}(S)>0.
\label{eq:polarity-composition}
\end{align}

The two quantities defined above allow us to distinguish how often an aspect occurs from the
orientation of the evaluations concerning it. For instance, an aspect which is mentioned often
can be predominantly evaluated in positive terms, while a less frequently mentioned one can
have a higher proportion of negative evaluations among its mentions. Likewise, in the case of
emotions, given $e\in\mathcal{E}$ we count the corresponding annotations as

\begin{equation}
M_e(S)=\sum_{r\in S}
\bigl|\{(i,t)\in\mathcal{I}\times\mathcal{T}:
(e,i,t)\in E(r)\}\bigr|.
\label{eq:emotion-mentions}
\end{equation}

The share $M_e(S)/\sum_{e'\in\mathcal{E}}M_{e'}(S)$, when defined, is thus a measure of the
relative weight of emotion $e$ among the emotion annotations. Notice that the functions
defined in Equations~\ref{eq:aspect-mentions} and~\ref{eq:emotion-mentions} are defined over
the whole of the respective vocabularies. When we consider non-generic labels only, we
restrict the labels which enter the analyses and the summations used to compute the shares,
without changing the functions themselves. For instance, the share of a non-generic emotion
$e\in\mathcal{E}^*$ among non-generic emotion annotations is given by
$M_e(S)/\sum_{e'\in\mathcal{E}^*}M_{e'}(S)$, provided that the denominator is positive. Since
the same aspect or emotion can be mentioned more than once in a review, we distinguish
measures based on annotations from those based on the number of reviews, i.e., $|S_{a,p}|$ and
$|S_e|$.

While with the distributions introduced above we characterize evaluations and emotions
separately, it is also interesting to consider how often combinations of annotations occur
within the same reviews. This is the purpose of the \emph{Aspect--Polarity--Emotion
Co-occurrence} panel, with which, e.g., we can investigate which aspects and polarities occur
in reviews featuring a particular emotion.

Let
\begin{align*}
A^*(r)&=\{(a,p,t)\in A(r):a\in\mathcal{A}^*\},\\
E^*(r)&=\{(e,i,t)\in E(r):e\in\mathcal{E}^*\}
\end{align*}
be the subsets of annotations of $r$ associated with non-generic labels. We define the
population with non-generic annotations from both families as

\begin{equation}
J(S)=\{r\in S:A^*(r)\neq\varnothing,\
E^*(r)\neq\varnothing\}.
\label{eq:joint-coverage-population}
\end{equation}

For a non-generic aspect and emotion, the count and share of co-occurrences associated with the
triple $(a,p,e)$ are defined as

\begin{align}
n_{a,p,e}(S)&=|J(S)\cap S_{a,p}\cap S_e|,
\label{eq:cooccurrence-count}\\
h_{a,p,e}(S)&=\frac{n_{a,p,e}(S)}{|J(S)|},
\qquad |J(S)|>0.
\label{eq:cooccurrence-share}
\end{align}

\begin{figure}[!htbp]
\centering
\includegraphics[width=0.92\linewidth,height=.67\textheight,keepaspectratio]{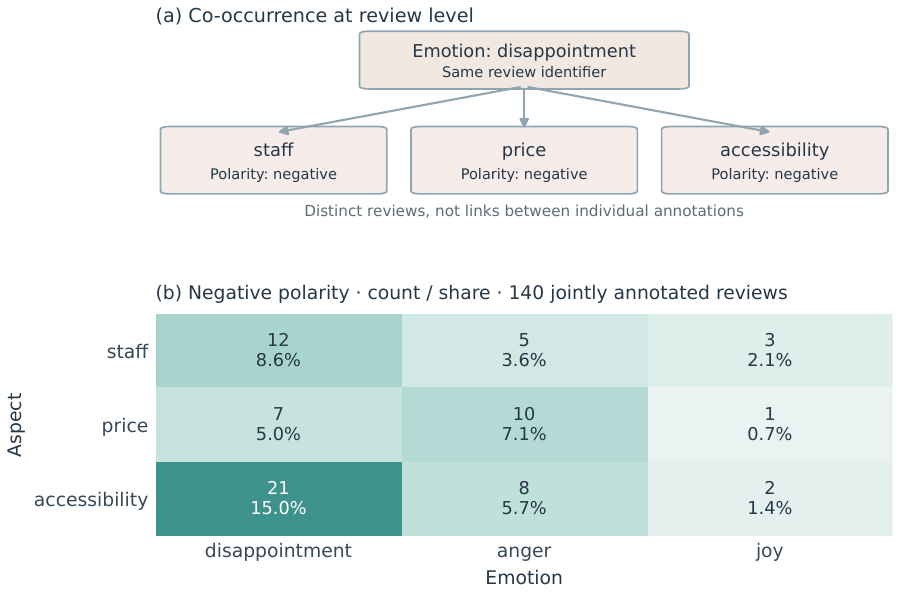}
\caption{Co-occurrences between aspects, sentiment polarities, and emotions: (a) linking
annotations through the review; (b) illustrative matrix for negative polarity. Cells report the
number of distinct reviews and the share among the 140 reviews with annotations from both
families. Illustrative data.}
\label{fig:cooccurrence}
\end{figure}

In Figure~\ref{fig:cooccurrence} we illustrate the matrix used to represent these quantities.
Notice that the denominator is the same for all the cells of the matrix, irrespective of the
polarity considered, and that sets of reviews corresponding to different cells can overlap,
since a review can contribute to more than one semantic combination.

Consider, for instance, Figure~\ref{fig:cooccurrence}(b), where 21 out of 140 reviews (15\%)
feature both a negative evaluation of accessibility and the emotion \emph{disappointment}. By
considering such combinations we can study the emotions occurring in reviews that contain
evaluations of specific components of tourism experiences. Notice, however, that the fact that
the emotion and the evaluation co-occur in the same review does not imply that the former is
attributable to the aspect considered.

Considering the geographical information in our model together with the semantic annotations,
we can study phenomena such as perceived accessibility, quality of hospitality, or emotions
associated with heritage experiences by looking at how they are distributed among territories
and individual places. In order to do so, we distinguish three measures pertaining to semantic
composition, prevalence, and frequency of mentions, respectively.

Let $\sigma$ denote a semantic signal defined by one or more labels from the same family $F$
and, for aspects, any conditions on polarity. Let $M_\sigma(S)$ denote the number of mentions of
the selected signal and $M_F(S)$ the total number of mentions of the family under consideration,
computed with respect to the same set of eligible labels. We further denote by

\[
S_\sigma=\{r\in S:M_\sigma(\{r\})>0\}
\]
the set of reviews containing at least one mention of the signal. For $|S|>0$, we define

\begin{align}
c_\sigma(S)&=\frac{M_\sigma(S)}{M_F(S)},
&&M_F(S)>0,
\label{eq:semantic-composition}\\
v_\sigma(S)&=\frac{|S_\sigma|}{|S|},
\label{eq:territorial-prevalence}\\
f_\sigma(S)&=100\frac{M_\sigma(S)}{|S|}.
\label{eq:mentions-frequency}
\end{align}

The first of the above measures accounts for the relative weight of the signal in the family
of mentions, the second yields the proportion of reviews in which the signal occurs, and the
third gives the number of mentions per hundred reviews. Notice that, unlike prevalence,
frequency can exceed 100, since a review may contain more than one mention of the signal. By
means of these measures, the geographical operations of the \emph{Aspects and Emotions}
environment enable us to study different properties of the spatial distribution of phenomena:

\begin{itemize}
\item \emph{Semantic Signals by Territory}.
Represents counts and shares $c_\sigma(S)$ by geographical unit, enabling the aspects and
emotions that most strongly characterize the semantic composition of reviews for each territory
to be identified.

\item \emph{Territorial Prevalence}.
Maps prevalence $v_\sigma(S)$ or frequency $f_\sigma(S)$, enabling the extent of phenomena to be
compared even across territories with unequal review volumes.

\item \emph{POI Concentration}.
Represents the geographical distribution of mentions using symbols proportional to absolute
counts, enabling the places in which specific semantic signals are concentrated to be
identified.
\end{itemize}

\begin{figure}[!htbp]
\centering
\includegraphics[width=\linewidth,height=.67\textheight,keepaspectratio]{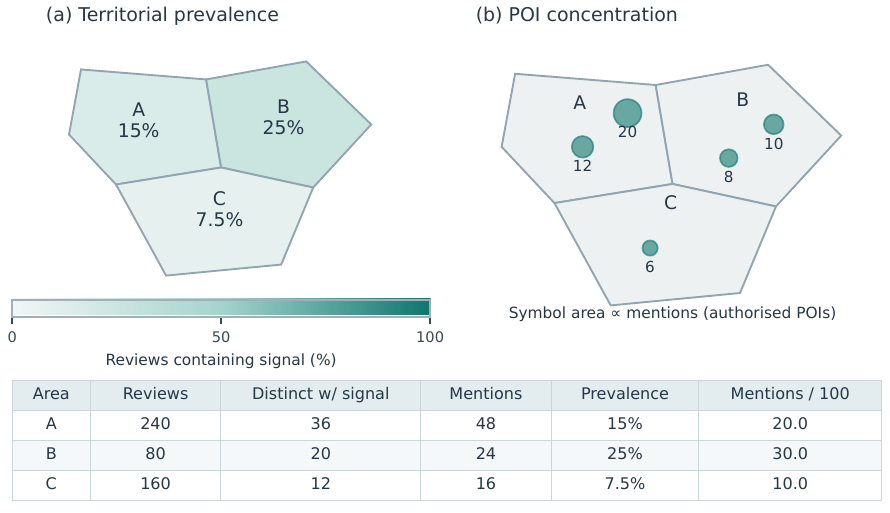}
\caption{Geographical representations of a semantic signal: (a) prevalence among reviews by
territorial unit; (b) absolute concentration of mentions at individual POIs. Counts and
territorial measures are shown below. Illustrative geometries and values.}
\label{fig:maps}
\end{figure}

The example in Figure~\ref{fig:maps} illustrates why it is useful to distinguish the above
measures. While territory A has more mentions than territory B (48 versus 24), in B the signal
occurs in a higher proportion of reviews (25\% versus 15\%), and there are also more mentions
per hundred reviews (30 versus 20). In the case of weaknesses in the tourism offering of
marginal territories, it is particularly important to be able to study these quantities
separately, since there may be relatively few observations and yet a substantial prevalence of
the phenomenon in question. As mentioned in Section~\ref{sec:overview}, by means of the
\emph{Comparisons} environment we can also compare two populations of reviews. Alongside the
panels pertaining to reputation, we have three panels for comparing their semantic content:

\begin{itemize}
\item \emph{Positive Aspect Comparison}.
Identifies differences between the components of the experience appreciated in the two groups,
enabling the strengths of the respective tourism offerings to be explored in greater depth.

\item \emph{Negative Aspect Comparison}.
Compares the distribution of weaknesses, enabling those that most strongly characterize each
group to be identified.

\item \emph{Emotion Comparison}.
Examines differences in the emotional composition of the two populations.
\end{itemize}

To compare the components of experiences that are positively or negatively evaluated, it is
useful to look at the relative weight of each aspect among the mentions of a given polarity.
For a non-generic aspect $a$ and polarity $p$, we define

\begin{equation}
q_{a\mid p}(S)=\frac{M_{a,p}(S)}{M_p(S)},
\qquad M_p(S)>0,
\label{eq:aspect-share-polarity}
\end{equation}
where $M_p(S)=\sum_{a'\in\mathcal{A}^*}M_{a',p}(S)$ is the total number of non-generic
mentions of polarity $p$. Notice the difference with Equation~\ref{eq:polarity-composition}:
there we fix the aspect and consider the distribution of polarities, whereas here we fix the
polarity and consider the distribution of aspects. For two populations $S_A$ and $S_B$,
whenever both shares are defined, we express their difference in percentage points as

\begin{equation}
D_{a,p}(A,B)=100\bigl(q_{a\mid p}(S_A)-
q_{a\mid p}(S_B)\bigr).
\label{eq:ab-semantic-difference}
\end{equation}

The same approach is used to compare emotional
compositions, considering the shares of mentions
associated with labels in $\mathcal{E}^*$.

\begin{figure}[!htbp]
\centering
\includegraphics[width=0.96\linewidth,height=.67\textheight,keepaspectratio]{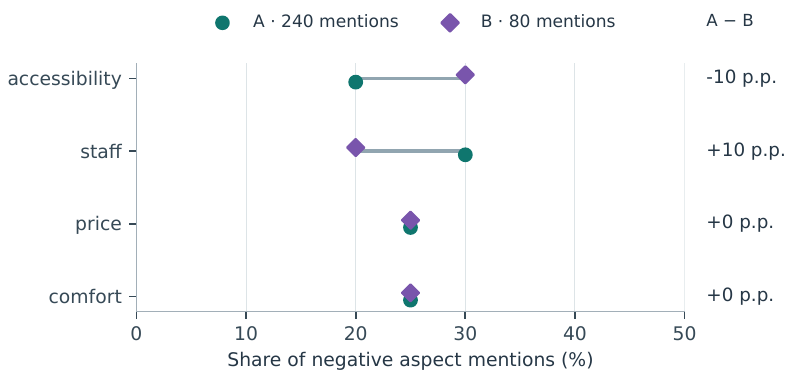}
\caption{Comparison of the composition of negative evaluations between two populations. Shares
refer to the non-generic negative mentions in each group (240 and 80 in the example);
differences are expressed in percentage points, following the A-minus-B convention. Illustrative
data.}
\label{fig:comparison}
\end{figure}

In the example of Figure~\ref{fig:comparison}, accessibility accounts for 20\% of the negative
mentions in group A and 30\% in group B, which yields a difference of $-10$ percentage points.
In other words, accessibility has a larger weight among the negative evaluations in B than in
A, although in the latter we have more mentions in absolute terms (48 versus 24). We may also
be interested in comparing the prevalence of evaluations among reviews rather than their
relative weight among mentions: to this end we apply the measure of
Equation~\ref{eq:territorial-prevalence} to individual aspects, as follows:

\begin{equation}
u_{a,p}(S_G)=\frac{|(S_G)_{a,p}|}{|S_G|},
\qquad G\in\{A,B\},\quad |S_G|>0.
\label{eq:ab-incidence}
\end{equation}

We can also compute, when available, the index $\operatorname{RSI}((S_G)_{a,p})$ to
characterize the overall evaluations expressed in the reviews that contain the selected
judgment. Notice that this is a reputation measure of a population of reviews selected on a
semantic basis, rather than a reputation measure of the aspect itself. By resorting to the
above operations we can thus examine differences in reputation between populations in greater
detail than in the previous subsection. For instance, when comparing two segments of the
accommodation offering, we can identify the components of the service that characterize the
evaluations of their respective visitors and further study the geographical or temporal
distribution of such evaluations.

\subsection{Individual POI and Spatial Context Analysis}\label{sec:profile}

So far we have considered populations of activities and observations at different levels of
aggregation. By focusing on a single place, we can relate reputational and semantic
information to specific components of its offering and examine such information with respect
to the territorial context in which the visitors' experiences take place. To investigate these
two aspects, we make use of the \emph{POI Profile} and \emph{Spatial Reputation Reasoning}
environments listed in Table~\ref{tab:t2}. With the \emph{POI Profile} environment, in
particular, we can perform the reputational and semantic operations introduced in the previous
subsections for an individual place, and further investigate the annotations and the
reputation of that place relative to specific populations, by means of the following panels:

\begin{itemize}
\item \emph{POI Identity}, \emph{Location}, and \emph{Information Summary}.
Identify the place and summarize its reputation-related information and the number of available observations.

\item \emph{Review Languages} and \emph{Reputation Trend}.
Enable reputation differences between linguistic groups and changes in evaluations over time to be examined.

\item \emph{Polarity Distribution} and \emph{Emotion Composition}.
Characterize components of the experience through the distribution of polarities associated with
aspects and the emotional composition of reviews.

\item \emph{Reviews and AI Evidence} and \emph{Annotation Excerpts}.
Link annotations produced by algorithms to their supporting textual evidence, when accessible,
enabling the relevance of classifications to be examined and possible errors, omissions, or
ambiguities in semantic processing to be identified.

\item \emph{POI and Territorial/Type Benchmarks}.
Contextualizes the reputation of the place through geographical and activity-type references,
distinguishing deviations from the overall tourism offering from those relative to comparable
activities.
\end{itemize}

The possibility of relating the information presented in aggregate form to individual
annotations and the corresponding textual evidence allows users to get a more detailed picture
of the information produced by the algorithms. In this way, tourism domain experts can draw on
their knowledge of the activities and of the visitors' experiences to contribute to the
examination of AI outputs, a capability whose role in applied research we discuss in
Section~\ref{sec:collaboration}.

A further point of interest when characterizing the reputation of a place is the choice of the
populations against which it is compared. Unlike the territorial comparisons described in
Section~\ref{sec:overview}, the individual benchmarks are defined according to the
geographical and activity-type characteristics of the POI under investigation. Let $S(l)$ be
the population of reviews associated with a POI $l$ in the investigation, and let $B_G(l)$ be
the review population corresponding to reference $G$, obtained by excluding the place $l$ and
retaining the same temporal and linguistic conditions. When both indices are available, we
express the difference in reputation as

\begin{equation}
\Delta_G(l)=\operatorname{RSI}(S(l))-
\operatorname{RSI}(B_G(l)).
\label{eq:poi-benchmark}
\end{equation}

\begin{figure}[!htbp]
\centering
\includegraphics[width=0.96\linewidth,height=.67\textheight,keepaspectratio]{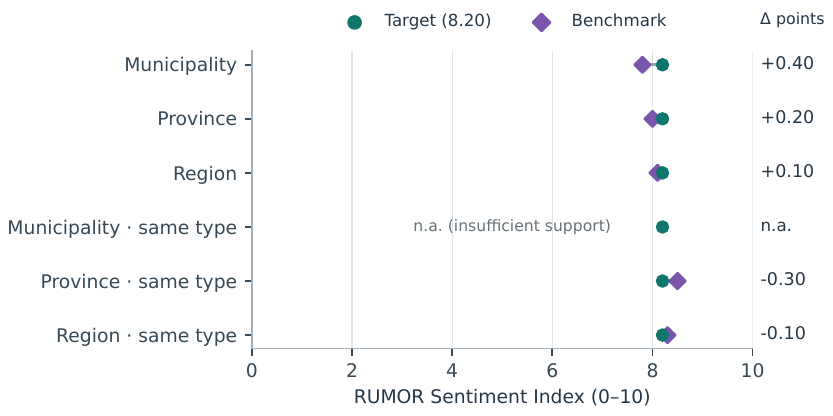}
\caption{Comparison between the reputation index of a POI and six territorial and activity-type
references. The circle represents the POI index, the diamond the benchmark, and $\Delta$ the
difference. References with insufficient support are not computed. Illustrative values.}
\label{fig:benchmarks}
\end{figure}

For each of the geographical scales we consider, namely municipality, province, and region, we
distinguish two reference populations: one comprising the activities in the territory, and one
comprising only the activities which belong to the primary subcategory of $l$, whether or not
this is also their primary subcategory. We thus obtain the six benchmarks shown in
Figure~\ref{fig:benchmarks}, whose computation requires a minimum number of supporting
observations and at least three POIs with an available index.

Looking at Figure~\ref{fig:benchmarks}, we can see
that the index for the POI is higher than that of
the other activities in the province
($\Delta=+0.20$), but lower than that of the other
activities of the same type in the province
($\Delta=-0.30$).
By distinguishing the references, we can therefore
characterize the reputation of the place from
different perspectives and select populations
appropriate for further semantic and temporal
investigations.

Whereas benchmarks use geographical information to define reference populations, the
\emph{Spatial Reputation Reasoning} environment considers the territory as the context in which
tourism experiences take place. The object of investigation therefore extends from the
individual POI to the activities, services, and attractions within its geographical
neighborhood.
\label{sec:spatial}

Consider, for instance, a restaurant in whose reviews we often find negative evaluations of
parking availability and accessibility. In order to investigate these evaluations further, we
may also want to consider information about nearby parking facilities, i.e., a different
component of the territorial offering. To this end, we use the \texttt{SRR} component
introduced in Section~\ref{sec:srr}, which makes use of a declarative representation of
knowledge about relationships between places. The existence of a nearby parking facility is a
first condition of interest, and by evaluating the ASP rules we can determine whether the
characteristics of the two places and the annotations of their respective reviews satisfy the
conditions for the relationship under consideration. In this way we distinguish the places
that are geographically close to the restaurant, the ones which are relevant to the
relationships contemplated by the knowledge base, and the ones for which the available
annotations support the identification of a candidate relationship. The context of such
relationships can be further examined by comparing the semantic profiles of the places
involved.

The \emph{Spatial Reputation Reasoning} environment in Table~\ref{tab:t2} supports further
exploration of this information through the following panels:

\begin{itemize}
\item \emph{POI Context}, \emph{Spatial Distribution}, and \emph{Context Map}.
Characterize the composition of nearby places by type and their geographical distribution,
enabling the components of the tourism offering relevant to the investigation to be examined.

\item \emph{Semantic Context Profile}.
Compares the distributions of aspects, their associated polarities, and emotions for the
reference POI with those of relevant places, enabling similarities and differences in perceived
experiences to be investigated in greater depth.

\item \emph{Candidate Relation Exploration}.
Supports examination of the candidate relationships identified through symbolic reasoning and
the semantic information supporting their identification.
\end{itemize}

\begin{figure}[!htbp]
\centering
\includegraphics[width=\linewidth,height=.67\textheight,keepaspectratio]{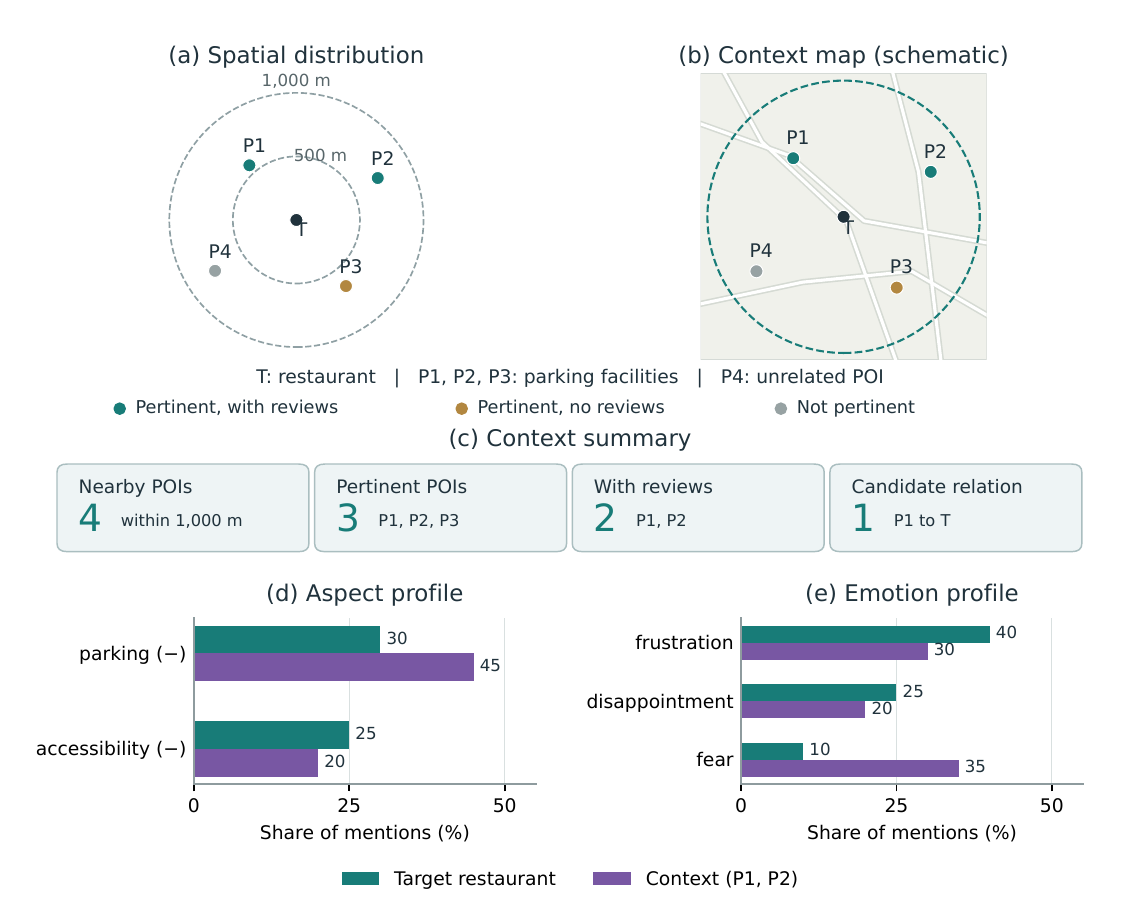}
\caption{Analysis of the spatial context of a restaurant: (a) radial distribution of nearby
places; (b) their geographical location; (c) summary of context information and candidate
relationships; (d) comparison of aspect and polarity profiles; (e) comparison of emotion
profiles. Shares are computed relative to mentions of the corresponding semantic family. Places,
geometries, values, and candidate relationships are illustrative.}
\label{fig:srr-context}
\end{figure}

In Figure~\ref{fig:srr-context} we illustrate the above operations using the example of the
restaurant. Figures~\ref{fig:srr-context}(a) and~\ref{fig:srr-context}(b) show four places in
the geographical neighborhood of the restaurant, three of which are parking facilities, and
for two of the latter we have reviews. In Figure~\ref{fig:srr-context}(c) we can see how the
context summary distinguishes the size of the geographical neighborhood, the relevance of the
places to the investigation, and the availability of observations, along with the number of
candidate relationships.

Looking at the semantic profiles in Figures~\ref{fig:srr-context}(d)
and~\ref{fig:srr-context}(e), we can compare the components of the experiences described in
reviews of the restaurant and of the nearby parking facilities. In our example, negative
evaluations of parking and accessibility occur in both profiles, whereas the composition of
emotion annotations differs. In particular, the larger share of mentions of \emph{fear} in the
profile of the parking facilities may suggest further investigation into the usability of
parking services. Notice that the information obtained from these comparisons complements that
used as a basis for deriving candidate relationships by symbolic reasoning.

For the sake of illustration, suppose that the characteristics of the restaurant and of
parking facility P1, together with the annotations of their respective reviews, satisfy the
conditions of an ASP rule. Reasoning then yields a candidate relationship between the two
places, and by examining the annotations and the corresponding textual evidence, domain
experts can contribute to investigating the meaning of this relationship. In this way, we can
resort to symbolic reasoning to formulate hypotheses of interest for further investigation,
extending the analysis of the reputation of an individual place to other components of the
tourism experience.

\FloatBarrier

\subsection{Composition of Analytical Investigations}\label{sec:analytical-composition}

By combining the operations described above we can conduct investigations along different
information dimensions and at different levels of aggregation. For instance, the study of the
reputation of a population may suggest a further semantic analysis, in turn motivating
investigations at the territorial or temporal scale, or comparisons with other populations.
Thus, the information obtained at a given stage of an investigation can be used to configure
subsequent operations, either by selecting new populations or by focusing on particular
components of tourism experiences.

Consider, for instance, the problem of studying seasonal variations in the reputation of the
accommodation offering. An operator may examine the evolution of the reputation of an
establishment with respect to activity-type and territorial references and, having identified
the periods featuring the largest deviations, examine the aspects and emotions occurring in
the reviews of those periods. Ultimately, by examining the individual annotations, it is
possible to relate the observed phenomena to the content of reviews. When addressing the same
problem from a territorial perspective, we can instead consider the accommodation
establishments in a destination, disaggregate the temporal analysis by municipality and type
of establishment, and resort to the semantic operations and geographical representations to
study the prevalence of weaknesses and compare their occurrence across segments of the
offering.

In Table~\ref{tab:t4} we give examples of questions that can be addressed with the analytical
operations of RUMOR from the two perspectives. While the questions differ, the representations
on which the computations operate and the definitions of the measures are the same.

\begin{table}[!htbp]
\centering\small\setlength{\tabcolsep}{4pt}
\caption{Examples of questions that tourism operators and territorial actors can address using
the analytical operations of RUMOR.}
\label{tab:t4}
\begin{tabular}{@{}>{\raggedright\arraybackslash}p{.22\textwidth}>{\raggedright\arraybackslash}p{.34\textwidth}>{\raggedright\arraybackslash}p{.37\textwidth}@{}}
\toprule
Analytical operation & Tourism operator & Territorial authority / network manager \\
\midrule
Reputation and volume &
How is my establishment perceived, and on which observations is this assessment based? &
How can the reputation of activities in the territory or network be characterized? \\
\addlinespace[2pt]
Benchmarks &
How does my POI compare with territorial and activity-type references? &
How does the reputation of an area compare with provincial and regional references? \\
\addlinespace[2pt]
Categories and languages &
Which segments of my offering and linguistic groups warrant further investigation? &
Which activity types and linguistic components of the corpus exhibit differences? \\
\addlinespace[2pt]
Temporal trends &
During which periods does the reputation profile change? &
What temporal or seasonal variations emerge across areas and activity types? \\
\addlinespace[2pt]
Aspects and emotions &
Which components of the experience are appreciated or criticized? Which emotions emerge? &
Which aspects and emotional signals recur across the tourism offering? \\
\addlinespace[2pt]
Co-occurrence &
Which emotions occur alongside evaluations of the different components of my offering? &
Which semantic combinations characterize areas and activity types? \\
\addlinespace[2pt]
Spatial distribution &
Do the weaknesses of interest also occur in the territorial context? &
Where are signals most prevalent relative to the volume of observations? \\
\addlinespace[2pt]
POI profile and evidence &
Which evaluations characterize my establishment, and how relevant are the extracted annotations? &
Which evaluations characterize a public attraction, and how relevant are the corresponding annotations? \\
\addlinespace[2pt]
Data coverage &
How many observations and annotations underpin the profile? &
Which segments of the territory are less well documented? \\
\addlinespace[2pt]
A/B comparison &
How do my activities or my group differ from the reference? &
Along which dimensions do two territories, networks, or homogeneous groups differ? \\
\addlinespace[2pt]
Spatial reasoning &
Which contextual elements and candidate relationships warrant further investigation? &
Which relationships between attractions and services may motivate new investigations? \\
\bottomrule
\end{tabular}
\end{table}

\FloatBarrier

Overall, the possibility of combining the operations allows us to progressively focus on the
phenomena of interest, moving from aggregate observations to specific populations, semantic
components, or individual observations. The choice of operations to perform and the
interpretation of the results are thus points of interaction between researchers and domain
experts in the collaborative research activities to which we turn in
Section~\ref{sec:collaboration}.

\section{Collaborative Research and Technology Transfer}\label{sec:collaboration}

The main goal of the collaborative research activities for which RUMOR is designed is to bring
together the expertise of computer scientists and the knowledge of tourism domain actors in
the design, testing, and refinement of AI-based analytical methods, with a view to applied
research and technology transfer. While knowledge of the characteristics of activities and
territories informs the choice of information to extract and computations to perform, the
results of such computations can in turn suggest further avenues of investigation to the
domain actors. To make this process effective, the analytical environment described in
Section~\ref{sec:analytics} is designed so that the results of the algorithms can be examined
also by users without specialized AI expertise, who can thus discuss their relevance to the
phenomena of interest. In particular, the contribution of domain actors to the design of the
analytical representations is part of the planned experimentation.

We consider Sardinia as the initial application context of RUMOR, since the variety of
destinations, the presence of small enterprises, the peculiarities of inland areas, and the
distribution of cultural heritage provide several perspectives from which to experiment with
AI technologies applied to tourism.

\subsection{The Contribution of Domain Experts}\label{sec:workflows}

In the experimentation, the contribution of tourism operators includes the provision of
reviews of their own establishments for which they hold the necessary rights of use. This
enables us to conduct investigations on information bases that account for the characteristics
of the respective application contexts. The questions in Table~\ref{tab:t4} illustrate some of
the information needs of operators and territorial actors, which can be further specified by
exploring the results of computations in RUMOR and by formulating further questions on the
basis of such results. In particular, the possibility of examining the annotations and their
supporting textual evidence (see Section~\ref{sec:profile}) enables domain experts to
contribute to the examination of AI outputs. Indeed, knowledge of the activities, the
services, and the ways in which visitors experience them may help identify extraction errors,
interpret ambiguous expressions, and point out information of interest which is not adequately
represented.

Consider, e.g., an accommodation operator who, when examining negative evaluations of
cleanliness, finds in the supporting textual evidence comments which actually concern the
maintenance of the premises. This observation suggests examining more closely how well the
classification method distinguishes the two aspects. The same operator might notice that it is
also important to distinguish between evaluations of the cleanliness of the rooms and that of
the common areas. While the former observation concerns the correctness of the extraction
method, the latter concerns the level of granularity at which the information should be
extracted. Both observations are relevant to experimentation with and refinement of the AI
methods in light of the characteristics of the application domain.

As far as territorial experts are concerned, their knowledge can also be relevant to the
interpretation of relationships between places. In the case of Spatial Reputation Reasoning,
for instance, knowledge of the organization of transport services, of the routes followed by
visitors, and of the access arrangements for attractions can help us examine the relevance of
candidate relationships and extend the knowledge encoded in the ASP rules. Overall,
interaction between researchers and domain actors concerns both what is worth investigating
and how adequate the computational methods are for the purpose. Feedback obtained through the
analytical environment can therefore inform the subsequent evaluation, specialization, and
refinement of the AI technologies.

\subsection{Specialization of Methods and Analyses}\label{sec:adaptation}

In our approach to applied research, we adopt a \emph{place-based} perspective, i.e., we take
into account the distinctive characteristics of places and territorial systems as well as the
knowledge of local actors (see, e.g.,~\cite{barca2009,mccann2015}). In the case of tourism,
the relevant characteristics include the geographical distribution of activities, the
organization of the tourism offering, the relationships between services and attractions, and
the ways in which visitors experience the territory. One implication for the information model
of RUMOR is that we should be able to define units of analysis according to the phenomena of
interest. Indeed, in the case of a destination, a network of businesses, or a tourism
itinerary, it may be meaningful to consider aggregations other than those based on
administrative boundaries. Likewise, when investigating an individual place, it may be useful
to consider its relationships with other components of the territorial offering, as in the
spatial reasoning described in Section~\ref{sec:srr}.

Complementary to the place-based perspective is the \emph{bottom-up} perspective, wherein
local actors contribute to defining the information needs on which the investigations are
based. The questions which we set out to address are thus dictated not only by what we can do
with the technologies at hand, but also by knowledge of the activities, the dynamics of the
territories, and the needs of those working in tourism. In RUMOR, such needs inform the choice
of the information to represent and of the computations to perform.

The \emph{tailor-made} perspective concerns how we specialize computational methods and
analytical operations to suit different application contexts. The information which we need to
characterize an experience at an accommodation establishment, for instance, may be quite
different from that which we need when studying a hiking itinerary or a cultural heritage
experience. The specialization of the technologies should therefore concern not only the
representations of the results, but also the information to be extracted, the domain
knowledge, and the computations required to address the specific needs.

Finally, the \emph{evidence-based} perspective concerns the empirical basis of investigations
and of the interpretations of tourism phenomena. In RUMOR we contribute to this perspective by
systematically representing reputational and semantic information derived from reviews. By
making the definitions of the measures and the size of the observed populations explicit, and
by providing access to the textual evidence supporting the annotations whenever possible, we
allow users to examine the information on which their interpretations rest. In this way, the
results of the computations can provide elements on which operators and territorial actors can
base their decisions, bearing in mind the characteristics and the limitations of the
observations available to them.

\begin{figure}[!htbp]
\centering
\includegraphics[width=0.90\linewidth,height=.35\textheight,keepaspectratio]{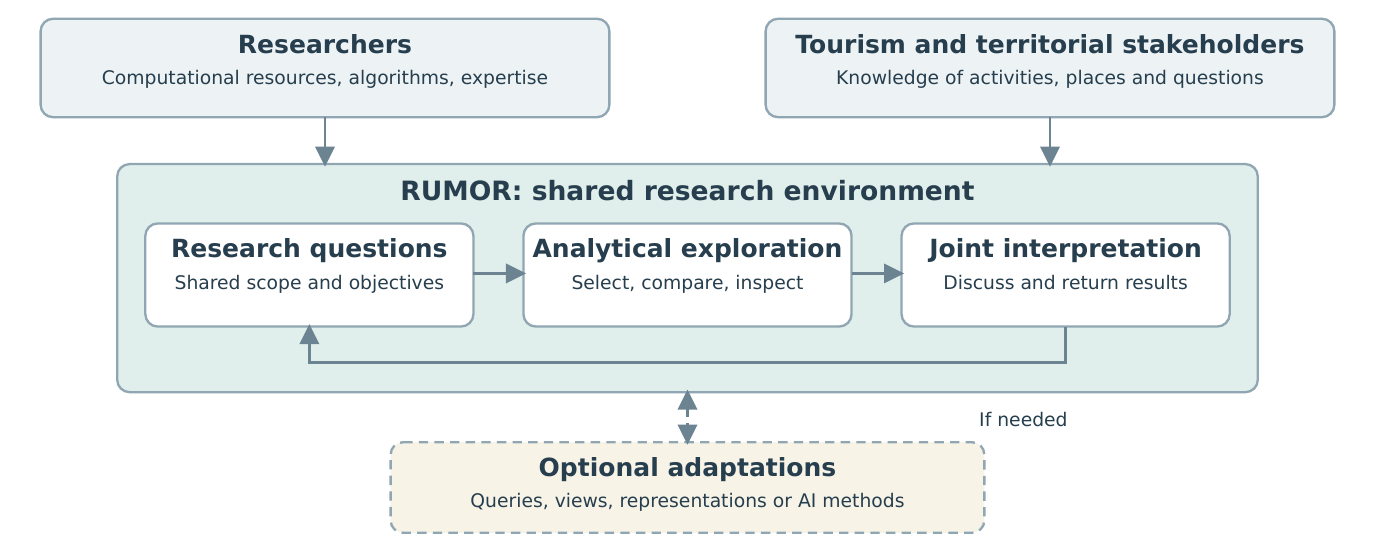}
\caption{Interaction between researchers and domain actors in experimentation with and
specialization of RUMOR methods and analytical operations.}
\label{fig:cooperation}
\end{figure}

Considering the above perspectives, we can see that the specialization of technologies can
concern several components of RUMOR. With reference to Figure~\ref{fig:cooperation}, we
distinguish four levels at which the interaction between researchers and domain actors can
inform specialization activities:

\begin{itemize}
\item \emph{Configuration of investigations.}
Definition of populations, aggregation units, and references consistent with the characteristics
of the tourism offering and the phenomena under investigation.

\item \emph{Analytical operations.}
Definition of measures, queries, and representations specific to the needs of the application domain.

\item \emph{Information model.}
Representation of attributes and relationships characterizing particular forms of organization
of activities, territories, and networks.

\item \emph{AI methods.}
Specialization of semantic representations, extraction methods, and the knowledge used in
symbolic reasoning operations.
\end{itemize}

The architecture described in Section~\ref{sec:architecture} supports these interventions by
enabling us to experiment with new computational procedures and analytical representations
according to the needs identified. In the following we consider three illustrative application
scenarios, in order to exemplify the different kinds of specialization that can be pursued in
applied research and technology transfer.

In the case of \emph{food and wine tourism}, consider a winery where visitors can participate
in tastings and visits. The operator may want to distinguish evaluations of the quality of the
products from those pertaining to hospitality, the experience of the visit, knowledge of the
local area, and the way in which production processes are presented to visitors. By examining
the annotations with the help of the operator, we can work towards the definition of a
taxonomy of aspects specific to food and wine tourism and experiment with methods for
extracting such information from reviews.

When considering \emph{tourism itineraries}, it is useful to study the geographical
distribution of activities with respect to the structure of the route, rather than just with
respect to the administrative units that it traverses. For instance, in the case of an
itinerary organized into stages, it may be interesting to characterize the reputation and the
components of experiences for each stage, taking into account the accommodation
establishments, services, and attractions associated with it. In this scenario, knowledge of
the organization of the route informs the definition of the relationships that should be
represented in the information model, and of the corresponding analytical operations.

As for \emph{cultural heritage}, consider a set of archaeological sites which are connected by
historical and cultural relationships. Alongside evaluations of accessibility and of the
usability of the sites, it may be of interest to investigate how well visitors understand the
cultural content and whether they recognize the relationships between the sites in the
experiences described in their reviews. In this case, the knowledge of heritage experts can
inform both the choice of the information to be extracted and the examination of the resulting
annotations, thereby contributing to the specialization of the AI methods for the domain.

What is common to the three scenarios above is that knowledge of the specific application
context informs the choice of the technologies and experimentation with them, while the
results of the computations enable the domain actors to get a better understanding of their
own information needs. Technology transfer can thus also take place by means of joint
experimentation and the specialization of methods for the contexts in which they are to be
used.

\section{Discussion and Conclusions}\label{sec:conclusion}

In this paper we have presented RUMOR, a collaborative platform for tourism intelligence that
combines generative and symbolic AI techniques for the analysis of tourism experiences. By
relating the information extracted from reviews to the characteristics of activities and
territories, we can conduct investigations at different scales and study reputation and the
semantic components of experiences along the activity-type, geographical, and temporal
dimensions of the tourism offering. Moreover, by resorting to spatial reasoning based on an
explicit, declarative representation of domain knowledge, we can complement these analyses
with the identification of candidate relationships between places.

A distinctive feature of RUMOR is the role we assign to its analytical environment in applied
research and technology transfer. In particular, by enabling tourism domain actors to explore
the results of computations and to examine the information on which they rest, we provide them
with the means to contribute to the formulation of investigations and to the examination of
the computational methods. The possibility of relating annotations to the corresponding
textual evidence is of particular interest to researchers, since they can obtain feedback
about the correctness and relevance of AI outputs. The approach is especially pertinent to
contexts characterized by small enterprises and heterogeneous territorial systems, where
information needs may vary considerably depending on the characteristics of the tourism
offering and on the ways in which visitors experience places. Collaboration with local actors
can thus guide experimentation with and specialization of AI technologies according to a
\emph{place-based} perspective, wherein knowledge of the territory informs the definition of
the methods and analyses.

When interpreting the results of the analyses, we have to bear in mind the selective nature
of reviews, the size and composition of the populations, and the accuracy of the AI outputs.
In particular, differences in review coverage, sources, and languages may affect comparisons
between populations. By providing measures of annotation coverage and explicit definitions
of the populations and operations, we aim to make the meaning of the resulting information
clear. The evaluation of semantic extraction methods and the examination of the relevance
of the candidate relationships obtained by symbolic reasoning remain central concerns.
Moreover, when conducting the collaborative activities, we have to take into account the
availability of the sources, the applicable terms of use, and the protection of confidential
information.

In the follow-up to this work we will consider both the evaluation of computational methods
and the adequacy of the representations and analytical operations with respect to the
information needs of domain actors. Further research will address the refinement of methods
for activity classification, reputation characterization, semantic extraction, and spatial
reasoning. Extending our investigations to other territories will give us the opportunity to
study the transferability of the technologies and the need for specialization according to
different ways of organizing the tourism offering. In this perspective, RUMOR provides a means
by which applied research and technology transfer can inform one another, drawing on the
complementarity of expertise in computer science and knowledge of tourism and territorial
systems.

\section*{Declaration on the Use of Generative AI}

The authors used ChatGPT (OpenAI) to assist with
the translation into English, language editing of the manuscript, and the preparation
of illustrative figures. The authors
reviewed and approved the resulting content and
take full responsibility for the scientific
integrity and accuracy of the work.

\begingroup\small\setlength{\bibsep}{3pt}
\bibliographystyle{unsrtnat}
\bibliography{references}
\endgroup

\end{document}